\documentclass{article}

\usepackage[sglblindworkshop, final]{neurips_2026}
\workshoptitle{Principles of Generative Modeling (PriGM)}

\usepackage[utf8]{inputenc} 
\usepackage[T1]{fontenc}    
\usepackage{hyperref}       
\usepackage{url}            
\usepackage{booktabs}       
\usepackage{amsfonts}       
\usepackage{nicefrac}       
\usepackage{microtype}      
\usepackage{xcolor}         
\providecommand{\email}[1]{\href{mailto:#1}{\texttt{#1}}}
\usepackage{amsmath}   
\usepackage{amssymb}   
\usepackage{amsfonts}
\usepackage{amsthm, mathtools}
\usepackage{pifont}
\usepackage[export]{adjustbox}  

\newtheorem{theorem}{Theorem}

\newtheorem{remark}{Remark}

\usepackage{graphicx}
\usepackage{pca}
\usepackage{subcaption,enumitem}
\usepackage{cleveref}
\usepackage{tikz}
\usepackage{booktabs}
\usepackage{multirow}
\usetikzlibrary{arrows.meta, calc}

\makeatletter
\newcommand{\appendixresultnumbering}{%
  \renewcommand{\thetheorem}{\thesection.\arabic{theorem}}%
  \renewcommand{\thelemma}{\thesection.\arabic{lemma}}%
  \renewcommand{\theproposition}{\thesection.\arabic{proposition}}%
  \renewcommand{\thecorollary}{\thesection.\arabic{corollary}}%
  \renewcommand{\theexample}{\thesection.\arabic{example}}%
  \renewcommand{\thefigure}{\thesection.\arabic{figure}}%
  \renewcommand{\thedefinition}{\thesection.\arabic{definition}}%
  \@addtoreset{theorem}{section}%
  \setcounter{theorem}{0}%
}
\pretocmd{\appendix}{\appendixresultnumbering}{}{}
\makeatother

\usepackage[disable,colorinlistoftodos,prependcaption,backgroundcolor=black!5!white,bordercolor=red, textsize=small]{todonotes}
\newcommand{\inlPC}[1]{\todo[inline]{{\textbf{PC:} \emph{#1}}}}

\newcommand{\cmark}{\ding{51}}
\newcommand{\xmark}{\ding{55}}

\title{
 Diffusion on a Continuous Latent Space for\\ Contextual Combinatorial Optimization
}

\author{%
    Gilles Févry\thanks{CERMICS, CNRS, ENPC, Institut
    Polytechnique de Paris, Marne-la-Vall\'ee, France
    (\email{gilles.fevry@enpc.fr}, \email{pierre-cyril.aubin@enpc.fr}, \email{axel.parmentier@enpc.fr}).}
  \And Yohann De Castro\thanks{Institut Camille Jordan, \'Ecole Centrale
    Lyon, CNRS UMR 5208, France; CERMICS, ENPC, Institut Polytechnique de
    Paris, France; and Institut Universitaire de France (IUF)
    (\email{yohann.decastro@ec-lyon.fr}).}
  \And Axel Parmentier\footnotemark[1]
   \And Pierre-Cyril Aubin-Frankowski\footnotemark[1]
}

\begin{document}

\maketitle

\begin{abstract}
We study the problem of generating diverse, high-quality solutions for contextual stochastic combinatorial optimization (CO) problems. Like decision-focused learning (DFL) and combinatorial optimization augmented machine learning (COAML), we work in
the continuous latent space of cost vectors of a canonical Mixed Integer Linear Programming (MILP) formulation, and delegate feasibility to an exact CO oracle. Where these approaches predict a single cost vector, and therefore commit to a single decision, we learn a conditional \emph{distribution} over cost vectors, here a Gibbs distribution, each draw of which is decoded into a feasible combinatorial solution. We obtain training samples from this target via a stochastic-localization Monte Carlo scheme, whose sampling process we amortize with a conditional Denoising Diffusion Probabilistic Model (DDPM), reducing inference cost to a handful of forward passes and a single oracle call. While a single DDPM draw remains competitive with standard baselines (Fenchel-Young Loss), it underperforms specialized expected-cost minimizers for single-point predictions. Instead, our generative approach is designed to approximate the mixture target $\rho_\beta(\cdot | x)$, from which a diverse set of feasible solutions can be drawn.
\end{abstract}

\section{Introduction: sampling instead of predicting in contextual CO}
\label{sec:motivation}

We target contextual stochastic optimization: consider a decision maker whose choice is influenced by an uncertain variable $\xi \in \Xi$. Though $\xi$ is unobserved, we assume access to a realization $x\in \calX$ of a context variable  correlated with $\xi$. The decision maker then selects a decision $y \in \calY$ according to a (stochastic) policy $\pi : \calX \rightarrow \calY$.  We assume to know how to embed $\calY$ in $\R^d$ and that the decision maker cannot sample from the conditional distribution $\mathbb{P}(\xi | x)$ (i.e.\ generate scenarios); instead, they can evaluate the cost $c(y,x,\xi)$ for any decision $y$ and instance $(x,\xi)$.

To better illustrate the setting, consider an assortment problem considered in one of our experiments: a retailer must choose from a finite catalog of products which subset of products to display to an incoming customer described by their full true preferences $(x,\xi)$. The retailer only knows some information $x$ about the customer (nationality, age,...). Once the retailer has proposed a subset $y$, the customer chooses one of the proposed products based on both $x$ and the unobserved features $\xi$. The retailer then earns the revenue associated with the customer choice: $-c(y,x,\xi)$. Given this, a natural target policy is to maximize revenue/minimize cost in expectation: 
\begin{equation*}
    \pi^* \in \argmin_\pi\bbE_{(x,\xi)\sim\mathbb{P}}(c(\pi(x), x, \xi)).
\end{equation*}
However, committing to a single deterministic assortment discards information that a downstream decision-maker often needs in stochastic settings. A \emph{range} of good assortments is more useful: it can be filtered with side information or business constraints absent from the model (e.g.\ sales targets), or several candidates can be proposed and the best one kept. In other words, we want to \emph{sample} from the set of good solutions rather than output a single prediction.

\paragraph{Contributions.}  We cast solution diversity for contextual CO as a conditional generative modeling problem over MILP cost vectors, rather than over solutions themselves, making feasibility guaranteed by construction. We first generate training data by sampling cost vectors from a target Gibbs distribution using a computationally expensive stochastic-localization sampler. We then fit a conditional DDPM, enabling the model to generalize the sampler across contexts $x$ and reduce inference to a single call to the CO oracle. The resulting model generates a diverse set of feasible candidate solutions, allowing an expert or downstream oracle to discriminate among high-quality alternatives.

\paragraph{Related works.} The idea of using a latent space over cost vectors of MILPs is the core idea of Decision-focused learning (DFL) and Combinatorial optimization augmented machine learning (COAML), see \citep{mandi_decision-focused_2024} and \citep{schiffer_combinatorial_2026} for reviews. Discrete diffusion with the Gibbs distribution as target have been considered by \citet{sanokowski_scalable_2025, sanokowski_diffusion_2025}, and with continuous diffusion over the cost space by \citet{zhao_diffusion-dfl_2025}, and by \citet{wang_gen-dfl_2026} for normalizing flows on CVaR. Latent spherical flow have also been used in \citet{kong_latent_2026,chemseddine2026sphericalflowssamplingcategorical}. In a related setting of discrete output, benefits of continuous vs discrete diffusion for LLM is a very active topic, e.g.\ discussed in  \citet{yang2026continuousdiffusionscalescompetitively}. Due to space constraints, we refer to Appendix~\ref{sec:related_works} for an in-depth discussion and comparison with our setting.

\vspace{-0.5em}
\section{Method:  DDPM on continuous cost space, decoded via MILP}
\label{sec:method}

\vspace{-0.5em}

\paragraph{A Gibbs distribution over solutions.}
A natural target for diverse solution generation is the Gibbs distribution $
q_\beta(y| x,\xi)
\propto
\exp\big(-\beta c(y,x,\xi)\big)
$ over $\calY$, 
where $\beta>0$ is the inverse temperature. As $\beta$ increases, this distribution concentrates on low-cost solutions and, in the limit $\beta\to\infty$, on optimal solutions. However, directly sampling from $q_\beta$ is challenging because the combinatorial space $\calY$ is discrete and typically exponentially large. We will instead work on a continuous latent space. 

\paragraph{From solutions to cost vectors.}
We assume that for every solution $y\in\calY$, there exists a direction $\theta \in \R^d$ such that $y$ can be recovered as
\[
y=y^*(\theta) \;\in\; \argmax\nolimits_{y' \in \calY} \; \langle \theta, y' \rangle .
\]
This is the standard oracle used in DFL and COAML: rather than predicting $y$ directly, one predicts a cost vector $\theta$ that induces it, hence forcing a compositional structure $x\rightarrow \theta \rightarrow y^*(\theta)$. The map $\theta \mapsto y^*(\theta)$ is piecewise constant, partitioning $\R^{d}$ into the normal cones of $\calY$'s vertices, and it lifts the discrete structure of $\calY$ into a continuous latent space. 

This reformulation is what enables us to turn the problem of \emph{sampling solutions} $y \sim q_\beta(\cdot | x)$ into the problem of \emph{sampling cost vectors} $\theta \sim \rho_\beta(\cdot | x)$ in the continuous space $\R^{d}$, and then decoding each draw through the CO oracle $y^*(\cdot)$,
\[
  \rho_\beta(\theta | x, \xi) \coloneqq
  \frac{\exp\!\big(-\beta \, c(y^*(\theta), x, \xi) -\frac{||\theta||^2}{2}\big)}{\int_{\R^d} \exp\!\big(-\beta \, c(y^*(\theta), x, \xi) -\frac{||\theta||^2}{2}\big) d\theta}.
\]
 
The Gaussian regularization can be viewed as an isotropic prior that ensures the integrability of the density over $\R^d$, also inducing a reweighting of the pushforward measure under $y^*$ relative to the Gibbs distribution $q_\beta$, as shown in Appendix~\ref{sec:reweighting}. The task cost, in turn, concentrates the distribution on cost vectors that decode to high-quality solutions. Since $\xi$ is unobserved at inference, our final target distribution is the conditional mixture $\rho_\beta(\cdot|x)$ and our target policy $\tilde\pi$ is its pushforward by $y^*$
\[ \tilde\pi(x) \coloneqq y^*(\theta_x), \quad \text{ where } \theta_x\sim \rho_\beta(\cdot|x) \coloneqq \bbE_{\xi | x}\big[
  \rho_\beta(\theta | x, \xi) \big].
\]

Although this policy is not designed to directly minimize the expected cost, it produces a distribution over decisions well suited to settings where multiple candidate solutions can be generated and the best one subsequently selected according to its anticipative cost. A distribution directly targeting the minimal expected cost would require additional assumptions, as briefly discussed in Appendix~\ref{sec:rho2}.

\vspace{-1em}
\begin{figure}[!h]
    \centering
    \includegraphics[width=1.0\linewidth]{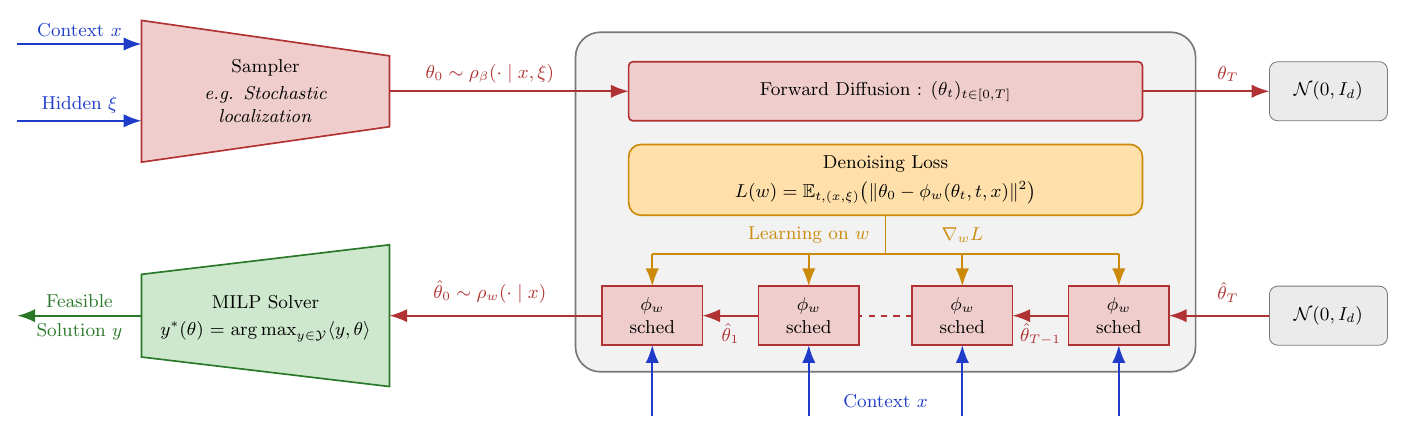}
    \caption{DDPM for decision-focused generative modeling. Given a context $x$ and unseen features $\xi$, a sampler generates a MILP cost vector $\theta_0 \sim \rho_\beta(\cdot | x,\xi)$, which serves as a ground-truth sample for training a DDPM conditioned on $x$. At inference time, the backward diffusion process generates a cost vector $\hat{\theta}_0$, which is then decoded by the CO oracle into a feasible decision $y$.}
    \label{fig:DDPM_diagram} \vspace{-1.5em}
\end{figure}
\paragraph{Inference and learning $\rho_\beta(\cdot|x)$.} At inference, we want to generate cost vectors $\theta$ conditioned on~$x$, which are then decoded by the CO oracle to obtain feasible combinatorial solutions $y$. 

We choose to use conditional DDPMs to generate $\theta$. Hence inference requires $T_{steps}$ reverse-time steps and one CO oracle call per generated $\theta$. Since we have a closed-form target, the training samples for DDPM can be obtained via sampling. Given training instances $(x,\xi)\sim\mathbb{P}$, we choose to generate samples $\theta_{x,\xi}\sim\rho_\beta(\cdot| x,\xi)$ using a stochastic-localization sampler, which requires $N\times m$ CO oracle and cost evaluation calls. This procedure is depicted in \Cref{fig:DDPM_diagram}. 

Importantly, none of the three components (sampler, generative model, or MILP decoder) is intrinsic to our framework: any target-consistent sampler, conditional generative model, or exact combinatorial oracle beyond MILP can be substituted in their place; see \Cref{fig:generic_diagram} and Appendix~\ref{sec:generic_framework}.


\paragraph{Stochastic localization sampler}

Since $y^*$ is piece-wise constant, we cannot use first-order sampling (e.g.\ Langevin) to sample from $ \rho_\beta(\cdot|x, \xi)$.  Instead we rely on a zeroth-order method: stochastic localization \citep{montanari_sampling_2025, eldan_thin_2013} which localizes on a target sample. Let $Z_t = t\,\theta +  B_t,$ where $\theta \sim
\rho_\beta(\cdot | x, \xi)$ and $(B_t)_{t\geq 0 }$ is a standard Brownian motion. The process $(Z_t)_{t\in[0,T]}$ is the unique strong solution of the SDE \citep{montanari_sampling_2025, liptser_statistics_1977}
\[Z_0 =0, \quad dZ_t = S(Z_t,t)dt + dB_t\]
where the drift $S(z,t) \coloneqq \bbE(\zeta| t\zeta +\sqrt{t}G=z)$ when $ (\zeta, G)\sim \rho_\beta(\cdot|x,\xi)\otimes N(0,I_d)$ admits a self-normalized representation against a matched Gaussian proposal as proven in Appendix \ref{sec:self_normalized_proof}:
\[
S(z,t)
= \frac{\bbE_{\zeta\sim \nu(\cdot | z,t)}\!\left[w(\zeta)\zeta\right]}
{\bbE_{\zeta\sim \nu(\cdot|z,t)}\!\left[w(\zeta)\right]}
\quad \text{with} \quad
\begin{array}{l}
\nu(\cdot | z,t)\coloneqq\mathcal{N}\!\left(\dfrac{z}{1+t},\dfrac{I_d}{1+t}\right),\\[2pt]
w(\zeta)\coloneqq\exp\!\left(-\beta\,c\!\left(y^*(\zeta),x,\xi\right)\right).
\end{array}
\]
Discretizing this SDE in $N$ timesteps and estimating $S$ by Monte Carlo with $m$ particles yields samples $\theta^{i}_{x, \xi}=Z_T^{i}/T$ that are approximately distributed as $\rho_\beta(\cdot|x,\xi) * N(0,I_d/T)$.


\paragraph{Choosing a single $y$.} At inference, the DDPM can be used in several ways when the decision maker must commit to a single choice: i) take the output of a single DDPM pass, which is the simplest option; ii) suppress the Gaussian noise in both the discretized SDE and the initialization, which yields a deterministic decision; iii) draw several DDPM passes and post-process the resulting empirical distribution $\hat{q}_\beta = y^*_{\#}\hat{\rho}_{\beta}$ on $\calY$, either by following its mode, which approximates the decision most likely to be optimal under $\mathbb{P}(\xi | x)$, or, if privileged information on $\xi$ is available, by picking the best of the drawn samples according to their (anticipated) costs.

\vspace{-0.5em}
\section{Experiments: simple polytope and assortment problem}

\vspace{-0.5em}

\paragraph{Argmax Problem.}

\begin{figure}[t]
    \centering
    \begin{minipage}{0.19\linewidth}%
        \centering
        \includegraphics[width=\linewidth,valign=t]{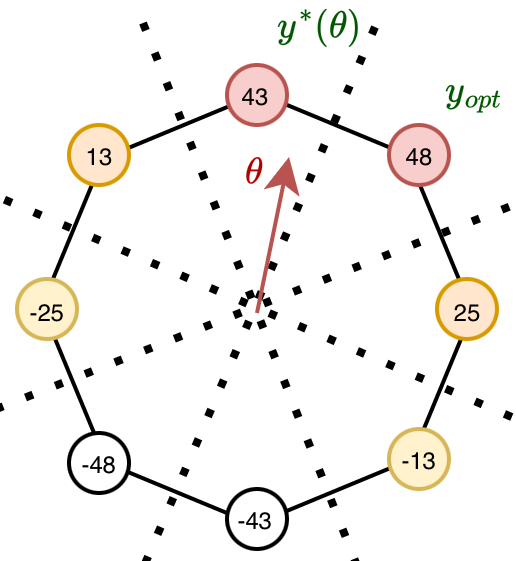}%
    \end{minipage}%
    \hfill
    \begin{minipage}{0.46\linewidth}%
        \centering
        \includegraphics[width=\linewidth,valign=t]{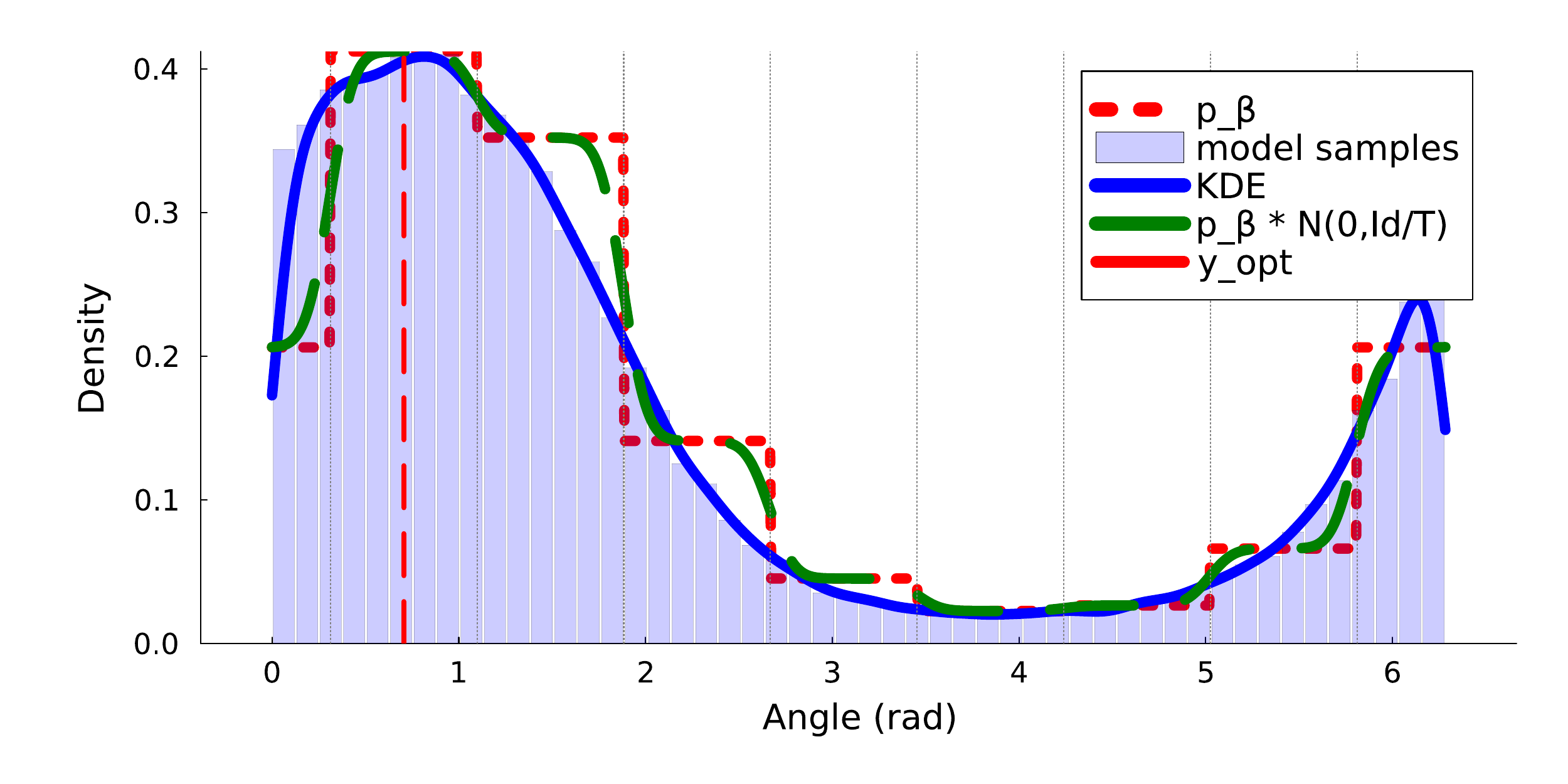}%
    \end{minipage}%
    \hfill
    \begin{minipage}{0.33\linewidth}%
        \centering
        \includegraphics[width=\linewidth,valign=t]{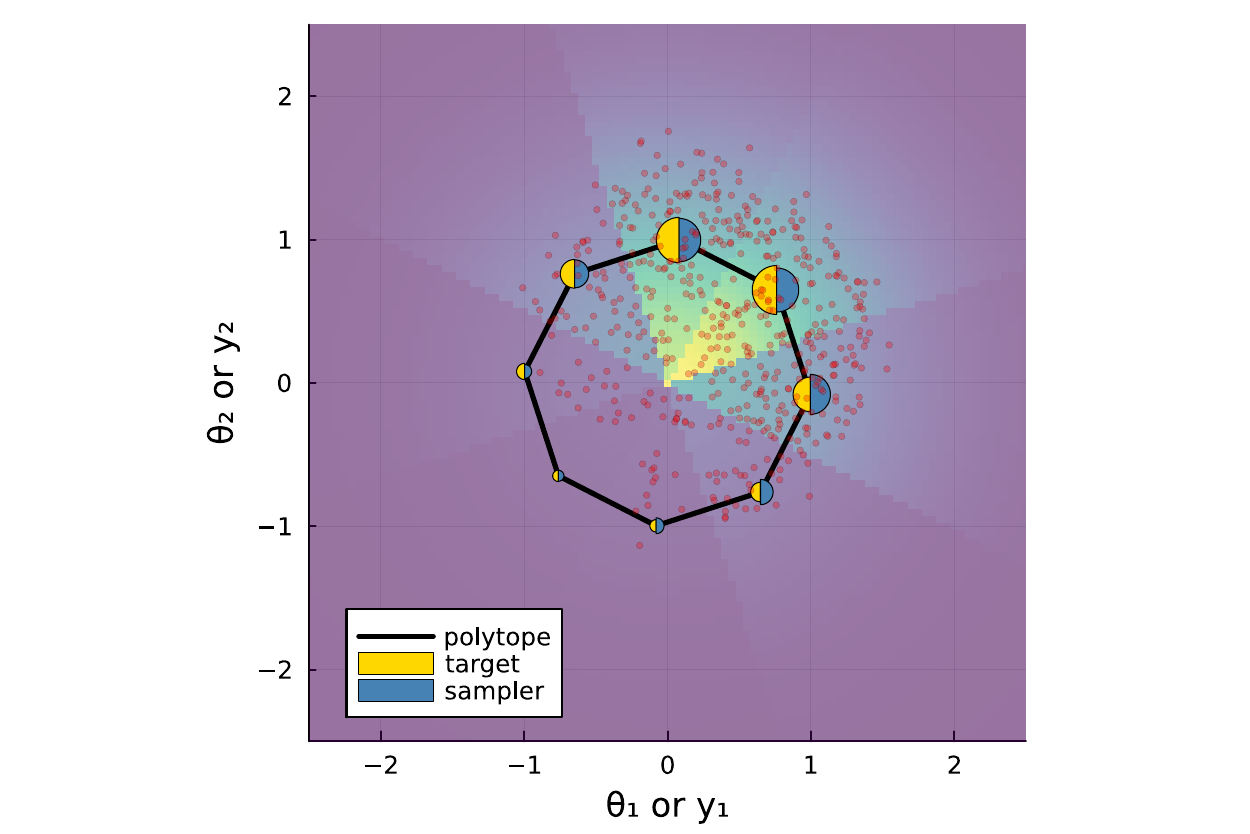}%
    \end{minipage}
    
    \caption{\textbf{Left:} Feasible solutions are the vertices of the regular octagon $\calY_8$. The white-to-red gradient indicates solution quality, with red denoting better solutions; the values in the circles show $100\times y^T\theta^*$. A predicted or sampled cost vector $\theta$ is mapped by the oracle $y^*$ to the polytope vertex whose normal cone contains $\theta$.
    \textbf{Middle:} Density of the angles of the sampled MILP costs vectors, compared to the target distribution $\rho_\beta$ and the analytical smoothed density targeted by the stochastic-localization sampler $\rho_\beta(\cdot|x,\xi) * N(0,I_d/T)$, y\_opt is the angle of the optimal vertex.
    \textbf{Right:} 500 sampled points (red dots) on a test instance. Sample distribution matches the target density (background), the true and sampled $y^*$ pushforward densities are shown on the vertices of $\calY_8$.}
    \label{fig:combined} \vspace{-1.5em}
\end{figure}

Our first experiment is a  non-stochastic argmax problem in which $\calY \subset \R^2$ and $\mathrm{Card}(\calY)=8$. We fix an unknown matrix $W \in \R^{2 \times 5}$ and observe contexts $x \sim \mathcal{N}(0, I_5)$. The ground-truth policy is $y^*(x) = \argmax_{y \in \calY_8} \langle y, Wx \rangle$ where $\calY_8$ is a regular octagon centered at the origin. See Appendix \ref{sec:argmax} for implementation and training details. Figure~\ref{fig:combined} shows that the DDPM model correctly fits the target distribution at inference, concentrating the mass where $\rho_\beta$ is high.

\paragraph{Stochastic Assortment Problem.}

Our second experiment is a stochastic contextual assortment problem in which a retailer selects a subset of $3$ products from a catalog of $20$, yielding $1140$ possible assortments. Customers choose the available product with the highest utility, or opt out if all available products have a lower utility than the no-buy option. Utilities depend on the fixed product catalog, observed customer features $x_c$, and a stochastic perturbation $\xi$. 
See Appendix~\ref{sec:assortment} for further details.

We evaluate whether the proposed generative models can match the predictive performance of methods explicitly designed to optimize expected revenue. To enable a direct comparison with deterministic (i.e.\, non-generative) baselines, we restrict the evaluation to a single predicted assortment and leave a systematic evaluation of the benefits of generating diverse solutions to future work. We compare against $5$-nearest neighbors, 
and against imitation of anticipative baselines using Fenchel-Young loss \citep{blondel_learning_2020,Baty2024}, and against empirical cost minimization~\citep{bouvier_primal-dual_2026}. For the generative models, we evaluate the best-performing trained model using either a single stochastic draw, the empirical mode over $50$ draws (\texttt{mode}), or a deterministic noise-free roll-out (\texttt{no~Noise}) for DDPM. Models are evaluated using the optimality gap $g(y)=\frac{c(y,x,\xi)-c(y_{opt},x,\xi)}{|c(y_{opt},x,\xi)|}$.

\begin{figure}[!h]
    \centering
    \includegraphics[width=1\linewidth]{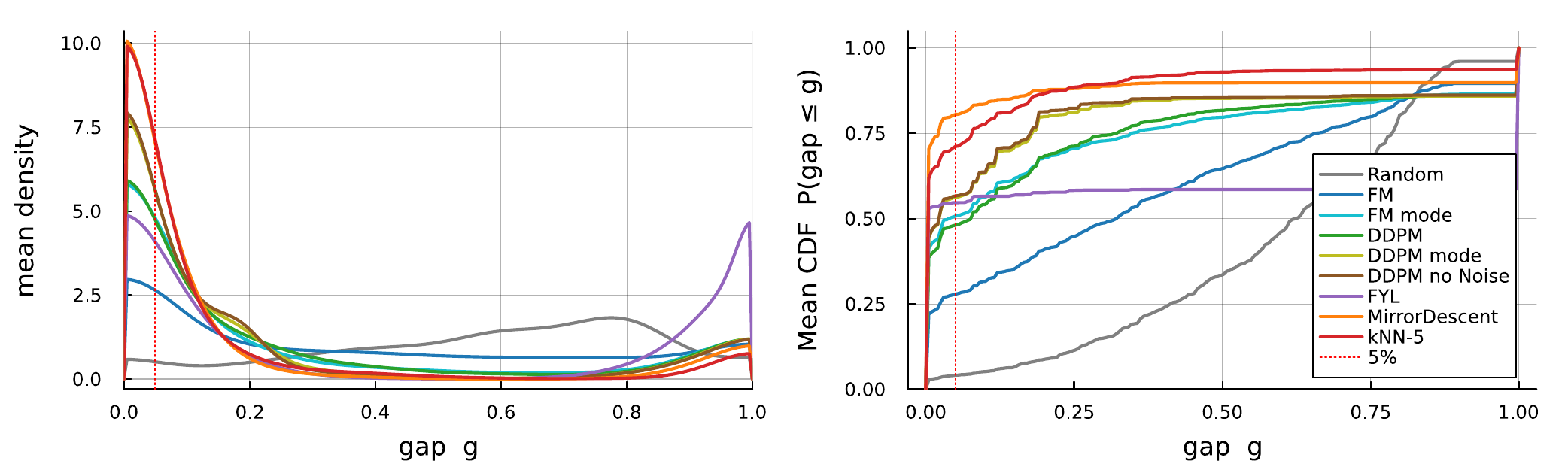}
        \caption{Distribution of the optimality gap of different methods, averaged over the test sets of the 20 benchmark seeds. \emph{Random}: feasible solution drawn uniformly. \emph{FM}: DDPM replaced by conditional Flow Matching. \emph{kNN-5}: best assortment on average over the $5$ nearest training instances.}
    \label{fig:gap_cdf_combined}
\end{figure}

 Results in Table~\ref{tab:final_results} in Appendix~\ref{sec:assortment_numerical_table} show that DDPM outperforms the vanilla Flow Matching counterpart (a more extensive comparison between the two is beyond the scope of this study). DDPM still generally underperforms expected-cost minimizers (kNN, MirrorDescent). Figure~\ref{fig:gap_cdf_combined} shows the gap distribution of generated solutions: while the model frequently generates high-quality solutions, it also assigns non-negligible probability to solutions with zero revenue ($g=1$), i.e.\, no-purchases. This follows directly from the target distribution: $\rho_\beta(\cdot |  x)$ is a mixture, over realizations of $\xi$, of distributions concentrated on the anticipative optimal set $\calY^*(x,\xi)$ (Appendix~\ref{sec:reweighting}), so its mode is the assortment most often optimal across $\xi$, not the one with best \emph{expected} revenue, and a no-purchase assortment can itself belong to this set for some $\xi'\ne\xi$, which explains the mass at $g=1$. Diversity here comes from this mixture and approximation error rather than the sampling temperature.

\nc

\clearpage
\newpage
\bibliographystyle{plainnat}
\bibliography{GM_neurips}

\clearpage
\newpage
\appendix
\part*{Appendix}
\section{Related Works}\label{sec:related_works}

\paragraph{Decision-focused learning.}
Decision-focused learning (DFL) reviewed e.g.\ in \cite{mandi_decision-focused_2024} is an emerging paradigm for solving contextual CO problems. Traditional predict-then-optimize (PTO) approaches train a predictor to minimize a generic prediction error on the cost vector of a MILP problem; at inference, this predictor is coupled with a CO oracle to produce feasible solutions. PTO decouples the training objective from decision quality: two very similar cost vectors can lead to solutions of very different quality. DFL instead trains the predictor end-to-end to directly minimize the task-level regret induced by the resulting decisions. When the downstream problem is a differentiable convex program, this can be achieved via implicit differentiation of its optimality conditions following~\citep{blondel2022efficient}. For combinatorial problems, whose solution is piecewise-constant in the predicted cost vector and therefore yields uninformative gradients, surrogate losses have been proposed instead, e.g.\ the SPO+ of \cite{elmachtoub_smart_2020} or the Fenchel-Young loss of \cite{blondel_learning_2020}, as well as imitation-learning schemes such as  mirror-descent-based policy training in \cite{bouvier_primal-dual_2026}. DFL has shown strong results across a wide range of contextual problems, and remains lightweight at inference, requiring only a single forward pass and one CO oracle call. However, these approaches collapse the conditional distribution over uncertain outcomes to a single direction $\theta$, and consequently to a single decision (or a single mode distribution if they regularize), discarding the diversity of near-optimal alternatives that a downstream decision-maker may wish to inspect, constrain further, or hedge against.

\paragraph{Replacing point-estimates with distributions}
A related line of work replaces point predictions with a distribution over the problem uncertain cost vectors of PTO and DFL. \textit{Diffusion-DFL} \citep{zhao_diffusion-dfl_2025} and  \textit{Gen-DFL} \citep{wang_gen-dfl_2026} learn a conditional generative model $p_w(\theta| x)$, via a diffusion model and a normalizing flow respectively, over the uncertain costs $\theta$, and solve the resulting decision, minimizing the expected decision cost and the CVaR respectively. These approaches both require historical pairs $(x, \theta)$ of the observed context and the \emph{realized} problem costs themselves, an assumption that does not always hold: in consumer-choice settings for instance, only the realized decisions of users are observed, not the latent utilities or costs that led to them. Our method  requires no historical cost vectors and instead trains a generative model on cost vector samples drawn from a Gibbs distribution that concentrates on regions that decode to low-cost solutions.

\paragraph{Discrete diffusion for combinatorial optimization.}
Diffusion models on discrete state spaces were introduced first in D3PM \citep{austin_structured_2021}. Therein a categorical variable is corrupted through structured transition matrices (uniform, discretized Gaussian, or absorbing). In continuous time, these are modeled as Markov jump processes by \citet{campbell_continuous_2022}. For combinatorial optimization on graphs, DIFUSCO \citep{sun_difusco_2023} trains such a model, with Bernoulli or Gaussian noise, on the $\{0,1\}$ indicator vector of the optimal solution of pre-solved TSP and MIS instances, and turns the final marginals into a feasible tour or independent set by greedy decoding and local search. T2T \citep{li_t2t_2023} keeps this supervised backbone and, at test time, alternates noise injection with gradient steps on a relaxation of the instance objective; Fast T2T \citep{li_fast_2024} distills the trajectory with an optimization-consistency loss so that one or a few denoising steps suffice; DISCO \citep{zhao_disco_2025} accelerates denoising through an analytically solvable reverse process and restricts sampling to a region selected by solution residues. Another approach is unsupervised: \citet{sanokowski_diffusion_2025} train a discrete-state diffusion model by minimizing an upper bound on the reverse Kullback--Leibler divergence to the Boltzmann distribution of a single instance energy, without requiring exact sample likelihoods, and \citet{sanokowski_scalable_2025} replace back-propagation through the whole trajectory by policy-gradient and self-normalized importance sampling objectives, which allows many more diffusion steps. Whether a discrete state space justifies its specialized kernels is debated even for large language models, where \citet{yang2026continuousdiffusionscalescompetitively} report continuous diffusion on par with discrete diffusion.

 \paragraph{Why our approach differs}
 None of these aforementioned techniques is suited for our study. 
 We never diffuse on $\calY$: the state is a cost vector $\theta\in\R^d$, and the generative model is a vanilla continuous DDPM with Gaussian kernels. Feasibility is obtained by construction, since every $\theta$ is decoded by the exact oracle $y^*(\theta)$; there is no relaxation, rounding, greedy decoding, or local search. The target is not an energy on $\calY$ but the Gibbs density $\rho_\beta(\theta\,|\,x,\xi)$ induced on $\R^d$ by a fixed decoder, so the same model is conditioned on the context $x$ and integrates the unobserved perturbation $\xi$ through the mixture $\rho_\beta(\cdot\,|\,x)$. The works above target a single deterministic instance energy, unsupervised or supervised on solved instances, whereas we train across instances $(x,\xi)\sim\mathbb{P}$ from cost evaluations and oracle calls alone, in a contextual stochastic setting. Finally, the cardinality of $\calY$ never enters the state space; only the embedding dimension $d$ does.

\paragraph{LSFlow}
Another line of works, close to our approach, is given by \citet{kong_latent_2026} which recently proposed a latent spherical flow policy for reinforcement learning (RL) with combinatorial actions. This approach learns a stochastic policy on the continuous space of cost vectors via spherical Flow Matching, delegating feasibility to a downstream combinatorial oracle. When the RL discount factor is set to $\gamma=0$ and under a uniform prior on the sphere, their first policy-improvement step targets exactly the same distribution on the latent space as our method. Two differences remain, however. First, their flow-matching model is trained via single-step importance sampling from the prior, whereas we train ours on samples drawn from the target distribution directly, obtained through a stochastic-localization sampler. Second, their formulation does not account for exogenous randomness $\xi$, as the reward is assumed deterministic given the state and action. 

\section{Using generative models and CO oracles beyond DDPM and stochastic localization}
\label{sec:generic_framework}

\begin{figure}[!h]
    \centering
    \includegraphics[width=1\linewidth]{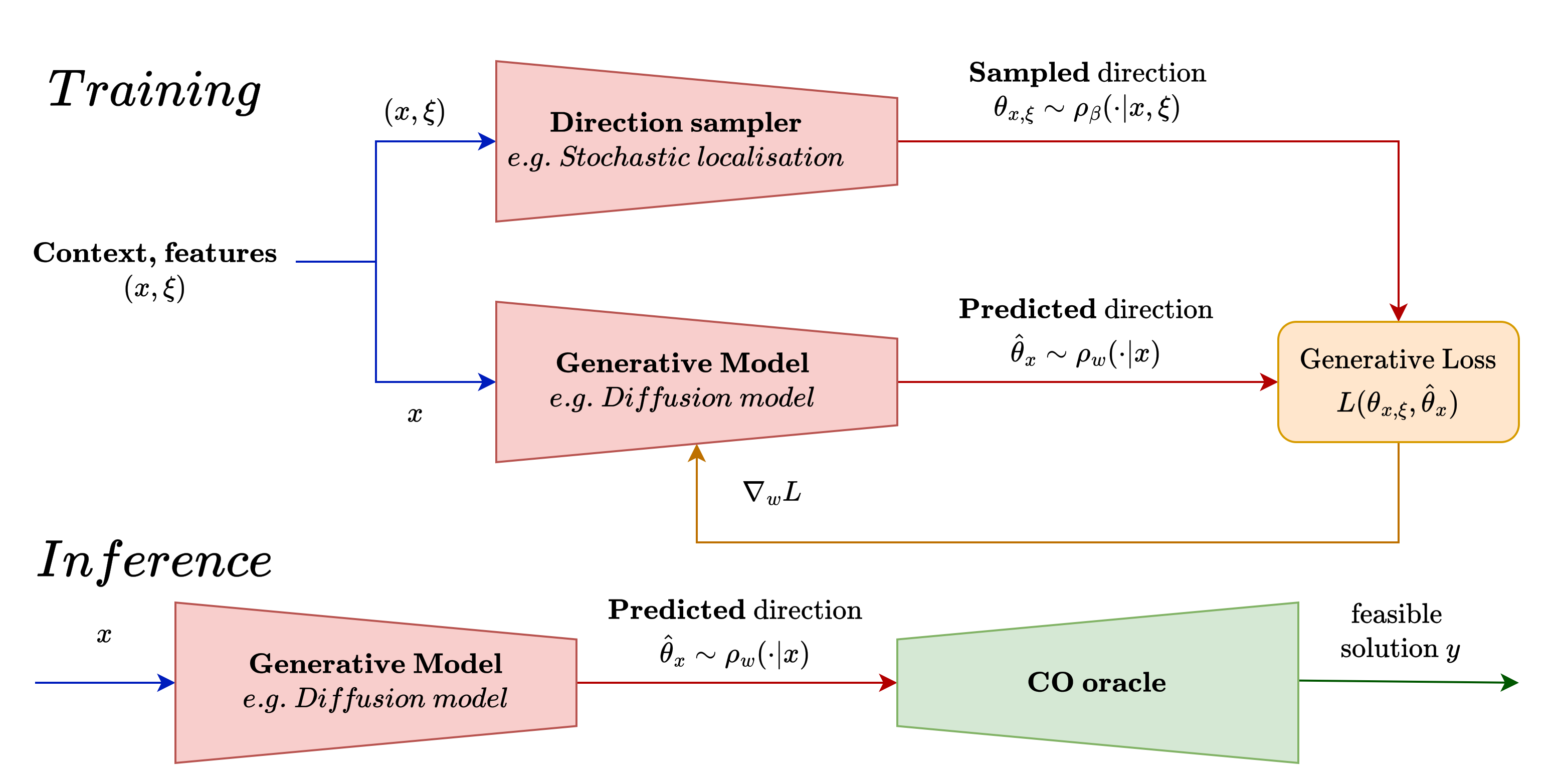}
    \caption{Generic instantiation of the framework. A \emph{sampler} produces training pairs $(\theta_{x,\xi},x)$ by querying only the cost oracle $c(\cdot,x,\xi)$ and the decoder $y^*(\cdot)$. A \emph{conditional generative model} is fit to these pairs, conditioned only on the context $x$, and at inference produces a sample $\hat\theta_x$ from its approximation of $\rho_\beta(\cdot |  x)$. A \emph{combinatorial oracle} decodes $\hat\theta_x$ into a feasible $y\in\calY$. The three modules never interact directly: the sampler only ever produces the pairs $(\theta,x)$, and the generative model only ever consumes them, so each module can be swapped for an alternative without requiring any change to the other two.}
    \label{fig:generic_diagram}
\end{figure}

The pipeline described in Section~\ref{sec:method} decomposes into two modules that communicate only through the intermediate training pairs $(\theta_{x,\xi}, x)$: a \emph{sampler} that draws from the target $\rho_\beta(\cdot |  x,\xi)$, and a \emph{conditional generative model} that is fit to these draws and amortizes the sampler across contexts $x$. Stochastic localization and DDPM are one convenient instantiation of this pair, but neither is intrinsic to the framework: any sampler with asymptotically consistent draws from $\rho_\beta$, combined with any conditional generative model expressive enough to approximate it, can be used without changing the rest of the method. Figure~\ref{fig:generic_diagram} depicts this generic pipeline; we discuss the two modules, and the decoder itself, in turn.

\paragraph{Alternative samplers.}
The role of the sampler is solely to produce, for a fixed $(x,\xi)$, draws of
$\rho_\beta(\theta |  x,\xi) \propto \exp(-\beta\,c(y^*(\theta),x,\xi))\,\varphi_1(\theta)$,
using only calls to the cost oracle $c(\cdot,x,\xi)$ and the decoder $y^*(\cdot)$. Because $y^*$ is piecewise constant, first-order samplers such as Langevin dynamics cannot be applied directly: the gradient of $\log\rho_\beta$ is that of the Gaussian prior, i.e.\ defined $\theta$ almost everywhere and undefined on cone boundaries. Stochastic localization sidesteps this issue by never differentiating $c\circ y^*$, instead estimating a Gaussian-smoothed drift via self-normalized importance sampling (Appendix~\ref{sec:self_normalized_proof}). Several zeroth-order alternatives share this property and could replace it, as for instance \textbf{Random-Walk Metropolis} on $\theta$, using $w(\theta)=\exp(-\beta c(y^*(\theta),x,\xi))\varphi_1(\theta)$ as unnormalized target density, and \textbf{Rejection or importance sampling} against the Gaussian prior directly. 

\paragraph{Alternative generative models.}
The generative model only needs to (i) accept conditioning on $x$ and (ii) be trainable from samples $\theta_{x,\xi}\sim\rho_\beta(\cdot |  x,\xi)$ without requiring their density. Besides the conditional DDPM  and vanilla Flow Matching used in the main text, other candidates include \textbf{Conditional normalizing flows} and \textbf{Conditional VAEs or GANs}.

\paragraph{Beyond MILP: a generic combinatorial oracle.}
In fact, nothing in the framework restricts the decoder to a \emph{linear} maximization oracle $y^*(\theta)=\argmax_{y\in\calY}\langle\theta,y\rangle$ over a MILP formulation. The only requirement is a combinatorial oracle $y^*$ that maps a parameter vector $\theta$ to a feasible, optimal $y\in\calY$ for the corresponding parameterized objective (linear, quadratic, or otherwise) such that every solution is reachable: for all $y\in\calY$, there exists a direction $\theta$ with $y=y^*(\theta)$. This includes \textbf{Quadratic objectives}, e.g.\ $y^*(\theta)\in\argmax_{y\in\calY}\, y^\top\theta\, y$ for a  matrix $\theta$, solved via a QUBO or quadratic-assignment solver and \textbf{Black-box combinatorial or metaheuristic solvers} (e.g.\ local search, branch-and-cut with a custom objective callback), as long as they return an optimal $y^*(\theta)$.

\section{Technical Proofs}

\subsection{Pushforward Measure and Reweighting}
\label{sec:reweighting}
Let $q_\beta(y | x,\xi)
\propto
    \exp\big(-\beta c(y,x,\xi)\big)$ denote the Gibbs distribution over solutions. We characterize the pushforward of $\rho_\beta(\cdot| x,\xi)$ through the oracle $y^*$. For a solution $y\in\calY$, let $N_y$ denote the corresponding normal cone, i.e.,
\[
N_y = \{\theta\in\R^d : y^*(\theta)=y\}.
\]
The normal cones $\{N_y\}_{y\in\calY}$ form a polyhedral fan: their interiors are pairwise disjoint, and their union covers $\R^d$ up to a Lebesgue-null set. In particular, for any distinct $y,y'\in\calY$, the intersection $N_y\cap N_{y'}$
is contained in a proper face and thus has zero Lebesgue measure.

Therefore, for all $y \in \calY$,
\begin{align}
\mathbb{P}_{\theta\sim\rho_\beta(\cdot| x,\xi)}
\big(y^*(\theta)=y\big)
&=
\mathbb{P}_{\theta\sim\rho_\beta(\cdot| x,\xi)}
\big(\theta\in N_y\big)\\
&=
\int_{N_y}\rho_\beta(\theta| x,\xi)\,d\theta\\
&=
\frac{
\exp\big(-\beta c(y,x,\xi)\big)
\displaystyle\int_{N_y}
\exp\left(-\frac{\|\theta\|^2}{2}\right)d\theta
}{
\displaystyle\sum_{y'\in\calY}
\exp\big(-\beta c(y',x,\xi)\big)
\int_{N_{y'}}
\exp\left(-\frac{\|\theta\|^2}{2}\right)d\theta
}. 
\label{eq:pushforward_general}
\end{align}

Thus, in general, the pushforward measure is a reweighted version of the Gibbs distribution $q_\beta$: each solution $y$ receives an additional weight given by the Gaussian measure of its normal cone.

\begin{remark}[\textbf{Symmetric case}]
\label{rem:symmetric_general}
The reweighting in \eqref{eq:pushforward_general} disappears whenever $\calY$ has enough symmetry. Concretely, suppose there is a group $G$ of orthogonal transformations of $\R^d$ (rotations/reflections/permutations that preserve distances) such that:
\begin{itemize}[leftmargin=1.5em,itemsep=0.1em,topsep=0.2em]
    \item[(i)] applying any $g\in G$ to a solution $y\in\calY$ gives another solution in $\calY$, and
    \item[(ii)] $G$ can map \emph{any} solution to \emph{any other} solution (i.e.\ $\calY$ is a single orbit of $G$).
\end{itemize}
Intuitively, this says $\calY$ "looks the same" from every one of its solutions, up to a distance-preserving change of coordinates.

Under this condition, all normal cones $N_y$ have the same Gaussian measure. The intuition is simple: since $g$ is orthogonal, it preserves the isotropic Gaussian density, and since $g\cdot\calY=\calY$, it maps the cone $N_y$ bijectively onto $N_{gy}$, so $N_y$ and $N_{gy}$ have the same Gaussian mass. Because (ii) lets us reach any $y'$ from any $y$ this way, \emph{every} normal cone has the same mass, and this common factor cancels in \eqref{eq:pushforward_general}:
\[
\mathbb{P}_{\theta\sim\rho_\beta(\cdot| x,\xi)}
\big(y^*(\theta)=y\big)
=
\frac{
\exp\big(-\beta c(y,x,\xi)\big)
}{
\displaystyle\sum_{y'\in\calY}
\exp\big(-\beta c(y',x,\xi)\big)
}
=
q_\beta(y| x,\xi).
\]
This is the case in the two experiments conducted in this paper:
\begin{itemize}[leftmargin=1.5em,itemsep=0.2em,topsep=0.2em]
    \item \textbf{The regular polytope} of Section~\ref{sec:argmax}: rotating/reflecting the octagon $\calY_8$ permutes its $8$ vertices among themselves, and any vertex can be rotated onto any other.
    \item \textbf{The assortment problem} of Appendix~\ref{sec:assortment}: $\calY$ consists of all $3$-product subsets out of $20$. Permuting the $20$ coordinates is an orthogonal transformation of $\R^{20}$, it maps valid assortments to valid assortments, and any $3$-subset can be permuted into any other $3$-subset. 
\end{itemize}
\end{remark}

\begin{remark}[\textbf{Link with $\mathbf{\rho_\beta(\cdot|x)}$}]
Since the pushforward operator $y^*\#$ commutes with mixtures (being linear in the measure), the pushforward of the mixture distribution $\rho_\beta(\cdot\mid x)$ through the oracle $y^*$ is simply the $\xi$-average of the pushforwards $y^*\#\rho_\beta(\cdot\mid x,\xi)$. As characterized above, this average is the reweighted Gibbs distribution in general, and reduces to $\mathbb{E}_{\xi |x}q_\beta(\cdot\mid x,\xi)$ under the symmetry condition of Remark~\ref{rem:symmetric_general}.
\[
y^*_\#\,\rho_\beta(\cdot| x)
\;=\;
\bbE_{\xi| x}\Big[y^*_\#\,\rho_\beta(\cdot| x,\xi)\Big].
\]
\end{remark}

\begin{remark}[\textbf{Concentration as $\beta\to\infty$}]
For each fixed $\xi$, as $\beta\to\infty$ the Gibbs distribution $q_\beta(\cdot| x,\xi)$ concentrates on the set of optimal solutions $\calY^*(x,\xi) \coloneqq \arg\min_{y\in\calY} c(y,x,\xi)$. Note that $\calY^*(x,\xi)$ need not be a single solution: in the assortment problem of Appendix~\ref{sec:assortment}, for instance, $c(\cdot,x,\xi)$ takes at most $21$ distinct values, so $\calY^*(x,\xi)$ is generically a set of assortments rather than a singleton. Correspondingly, $\rho_\beta(\cdot| x,\xi)$ concentrates its mass on $\bigcup_{y\in\calY^*(x,\xi)} N_y$, the union of normal cones of the optimal solutions, distributed across them in proportion to their Gaussian mass. Since this holds for (Lebesgue-)almost every $\xi$, marginalizing over $\xi |  x$ preserves this concentration: as $\beta\to\infty$, the pushforward $y^*_\#\,\rho_\beta(\cdot |  x)$ converges to the law, induced by $\xi\sim\bbP(\cdot |  x)$, of a solution drawn from $\calY^*(x,\xi)$ with probability proportional to normal-cone mass (a point mass at $y^*(x,\xi)$ whenever the optimum is unique).
\end{remark}

\subsection{Self-normalized representation}
\label{sec:self_normalized_proof}
\begin{theorem}
Let $(\zeta, G) \sim \rho_\beta(\cdot | x, \xi) \otimes \mathcal{N}(0, I_d)$. The drift $S(z,t) = \bbE[\zeta | t\zeta + \sqrt{t}G = z]$ admits a self-normalized representation against a matched Gaussian proposal:
\begin{equation}
\label{eq:self_normalized_rep}
S(z,t) = \frac{\bbE_{\zeta \sim \nu(\cdot | z, t)}\!\left[w(\zeta)\,\zeta\right]}{\bbE_{\zeta \sim \nu(\cdot | z, t)}\!\left[w(\zeta)\right]},
\end{equation}
where the proposal distribution $\nu(\cdot | z, t)$ and the Gibbs weight function $w(\zeta)$ are defined by:
\begin{align}
\nu(\zeta | z, t) &= \mathcal{N}\left(\, \frac{z}{1+t}, \, \frac{1}{1+t} I_d\right), \label{eq:proposal_def} \\
w(\zeta) &= \exp\!\left(-\beta\,c\left(y^*(\zeta), x, \xi\right)\right). \label{eq:weight_def}
\end{align}
\end{theorem}

\begin{proof}
By conditioning on the event $t\zeta + \sqrt{t}G = z$ (or equivalently $\zeta + \frac{1}{\sqrt{t}}G = \frac{z}{t}$), Bayes' rule yields:
\begin{equation}
\label{eq:app_score_basic_bayes}
S(z,t) = \bbE\left[\zeta \;|\; \zeta + \frac{1}{\sqrt{t}}G = \frac{z}{t}\right] 
= \frac{\int_{\R^d} \zeta \,\varphi_{1/\sqrt{t}}\!\left(\frac{z}{t} - \zeta\right) \rho_\beta(\zeta | x,\xi) \, d\zeta}
{\int_{\R^d} \varphi_{1/\sqrt{t}}\!\left(\frac{z}{t} - \zeta\right) \rho_\beta(\zeta | x,\xi) \, d\zeta},
\end{equation}
where $\varphi_\sigma(u)$ denotes the density of $\mathcal{N}(0, \sigma^2 I_d)$. Assuming the prior $\rho_\beta(\zeta | x, \xi) \propto \exp\bigl(-\beta c(y^*(\zeta), x, \xi)\bigr) \varphi_1(\zeta)$, equation~\eqref{eq:app_score_basic_bayes} rewrites as:
\begin{equation}
S(z,t) = \frac{\int_{\R^d} \zeta \,\varphi_{1/\sqrt{t}}\!\left(\frac{z}{t} - \zeta\right) \exp\bigl(-\beta c(y^*(\zeta), x, \xi)\bigr) \varphi_1(\zeta) \, d\zeta}
{\int_{\R^d} \varphi_{1/\sqrt{t}}\!\left(\frac{z}{t} - \zeta\right) \exp\bigl(-\beta c(y^*(\zeta), x, \xi)\bigr) \varphi_1(\zeta) \, d\zeta}.
\end{equation}

Next, we complete the square for the Gaussian product $\varphi_{1/\sqrt{t}}\!\left(\frac{z}{t} - \zeta\right) \varphi_1(\zeta)$:
\begin{align*}
\varphi_{1/\sqrt{t}}\!\left(\frac{z}{t} - \zeta\right) \varphi_1(\zeta) 
&\propto \exp\left( -\frac{t}{2} \left\| \frac{z}{t} - \zeta \right\|_2^2 - \frac{1}{2} \|\zeta\|_2^2 \right) \\
&\propto \exp\left( -\frac{1+t}{2} \left\| \zeta - \frac{z}{1+t} \right\|_2^2 \right) \\
&\propto \nu(\zeta | z, t).
\end{align*}
Thus, the product is proportional to the density of $\mathcal{N}\!\left(\frac{z}{1+t}, \frac{1}{1+t} I_d\right)$. Since the normalizing factor depends only on $(z, t)$, it cancels out between the numerator and denominator of~\eqref{eq:app_score_basic_bayes}. 

Substituting $w(\zeta) = \exp\bigl(-\beta c(y^*(\zeta), x, \xi)\bigr)$ yields the desired self-normalized representation:
\[
S(z,t) = \frac{\int_{\R^d} \zeta \, w(\zeta) \, \nu(\zeta | z, t) \, d\zeta}{\int_{\R^d} w(\zeta) \, \nu(\zeta | z, t) \, d\zeta}
= \frac{\bbE_{\zeta \sim \nu(\cdot | z, t)}\!\left[w(\zeta)\,\zeta\right]}{\bbE_{\zeta \sim \nu(\cdot | z, t)}\!\left[w(\zeta)\right]}.
\]
\end{proof}

\section{Argmax Problem}
\label{sec:argmax}

\subsection{Setting}

The first experiment is a simple linear and non-stochastic setting in which $\calY \subset \R^2$. This setting enables us to easily visualize samples and to conduct sanity checks.

\paragraph{Model.}

Let $W$ be a fixed (unknown) Standard Gaussian matrix of size $2\times 5$. Each problem instance is generated by drawing a context vector $x \sim \mathcal{N}(0, I_5)$. The true underlying cost vector is defined by the linear model:
\[
\theta^*(x) = \frac{Wx}{\|Wx\|}, \quad W \in \R^{2 \times 5}.
\]
Let $\calY_8$ be a regular octagon centered at the origin. The goal is to map an instance $x$ to the vertex $y$ of $\calY_8$ that is most aligned with $\theta^*(x)$.
\[
y^*(x) = \argmax_{y \in \calY_8} \langle y, \theta^* (x) \rangle.
\]
Finally, the cost of proposing solution $y\in \calY_8$ for instance $x$ is set to:
\[c(y,x) = -\langle y, \theta^*(x) \rangle. \]

\paragraph{Datasets.}

We generate a training and a test set of 1000 instances each. Figure \ref{fig:combined} shows results at inference for the first instance of the test dataset.

\subsection{Implementation details}

\paragraph{Model architecture.}

The DDPM network architecture is a multilayer perceptron (MLP) composed of two $\tanh$ activated hidden layers where the input $z$ is composed of time $t$ noised sample $\theta_t$ as well as the context $x$ used for conditioning:
\begin{align*}
z &= 
(x,\, \theta_t,\, t),  &&x\in \R^{5}, \quad \theta \in \R^{2}, \quad t \in \R\\
h_1 &= \tanh(W_1 z + b_1),
    && W_1 \in \R^{32 \times 8},
    \quad b_1 \in \R^{32} \\
h_2 &= \tanh(W_2 h_1 + b_2),
    && W_2 \in \R^{16 \times 32},
    \quad b_2 \in \R^{16} \\
\hat{\theta} &= W_3 h_2 + b_3,
    && W_3 \in \R^{2 \times 16},
    \quad b_3 \in \R^{2}.
\end{align*}

\paragraph{Hyperparameters.}

We use the following hyperparameter for the Stochastic-Localization sampler and Denoising Diffusion Probabilistic Model.

\begin{table}[h]
\centering
\caption{Hyperparameter Configurations for the Sampler and DDPM Trainer.}
\label{tab:hyperparameters}

\begin{subtable}[t]{0.45\textwidth}
\centering
\caption{Sampler Configuration}
\label{tab:sampler_config}
\begin{tabular}{lll}
\toprule
\textbf{Parameter} & \textbf{Symbol} & \textbf{Value} \\
 \midrule
Inverse Temp. & $\beta$ & $3.0$ \\
Time discretization & $N$ & $20$ \\
Monte-Carlo particles & $m$ & $3$ \\
Schedule & \texttt{sched} & \text{geometric} \\
Final time & $T$ & $100.0$ \\
\bottomrule
\end{tabular}
\end{subtable}
\hfill 
\begin{subtable}[t]{0.50\textwidth}
\centering
\caption{DDPM Trainer Configuration}
\label{tab:ddpm_config}
\begin{tabular}{lll}
\toprule
\textbf{Parameter} & \textbf{Symbol} & \textbf{Value} \\
 \midrule
Number of epochs & $K$ & $50$ \\
Batch Size & $B$ & $1$ \\
Learning Rate & $\eta$ & $10^{-3}$ \\
Diffusion Steps & $T_{\text{steps}}$ & $10$ \\
Start Beta & $\beta_{\text{start}}$ & $10^{-4}$ \\
End Beta & $\beta_{\text{end}}$ & $0.02$ \\
Schedule & \texttt{schedule} & \text{cosine} \\
\bottomrule
\end{tabular}
\end{subtable}

\end{table}


\section{Stochastic assortment experimental details}
\label{sec:assortment}
\subsection{Setting}

\paragraph{Model.}
We use the model proposed in \citet{bouvier_primal-dual_2026}. For a given problem seed, a product catalog $(x_{p_i})_{i \in \{1,\dots,20\}}$ and a preference matrix $P$ are fixed once and for all incoming customers. Products and customers are described by feature vectors, respectively $x_p \in \R^3$ and $x_c \in \R^5$. Customers buy the product that provides them with the highest utility, or buy nothing if this utility falls below the opt out threshold $U_{x_c,\xi}^0$. The utility of customer $x_c$ for product $i$, and the opt out utility, are given by
\[
U_{x_c,\xi}^i = x_{p_i}^\top P\, x_c + \xi_{c,i}, \qquad U_{x_c,\xi}^0 = \xi_{c,0}.
\]

\paragraph{Fixed product catalog and preference matrix.}
For each product $i \in \{1,\dots,20\}$, the coordinates of $x_{p_i}$ are drawn independently from a uniform distribution on $[1,10]$, i.e.\ $x_{p_i}^j \sim \mathcal{U}([1,10])$. The first coordinate of $x_{p_i}$, $x_{p_i}^1$, represents the price of product $i$. The preference matrix $P \in \R^{3\times 5}$ has a first row equal to $-0.7$, with its remaining entries drawn from a uniform distribution on $[0,1]$.

\paragraph{Customer context.}
The customer context $x_c$ varies across customers and is drawn from $\mathcal{N}(\mathbf{1}_5, I_5)$. The positive mean of $x_c$ ensures that, in most cases, customer utility decreases with price, so that the customer's and the retailer's objectives are antagonistic.

\paragraph{Decision and revenue.}
Given an assortment $y \in \{0,1\}^{20}$ of three products, i.e.\ such that $y^T \mathbf{1}_{20}=3$, the customer chooses the available option maximizing their utility.
\begin{equation}
    i_{x_c, \xi}^*(y) = \argmax_{i \,:\, y_i = 1,\; U_{x_c,\xi}^i > U_{x_c,\xi}^0} U_{x_c,\xi}^i,
\end{equation}
and the retailer earns the price of the selected option.
\begin{equation}
    R(y, x_c, \xi) = \begin{cases} x_{p_{i_{x_c, \xi}^*(y)}}^1 & \text{if a purchase occurs}, \\ 0 & \text{otherwise.} \end{cases}
\end{equation}
The goal of the retailer is therefore to maximize its reward over the set of feasible assortments, i.e.\ to minimize the cost $c(y,x_c,\xi) = -R(y, x_c, \xi)$

\paragraph{Datasets.}

We generate 20 benchmark seeds with each having its own preference matrix $P$ and product catalog $(x_{p_i})_{i \in \{1,\dots,20\}}$. For each seed, we create a training dataset of 400 customers and select models on a validation set of 200 customers. Finally we evaluate the selected models on test datasets of 1000 customers.

\subsection{Canonical MILP associated with the learning task}

Since the retailer faces an assortment problem under a cardinality constraint, it is natural to formulate the learning task as learning the unknown underlying score values of a top-3 selection problem with the same constraint. Our goal is to map $x_c$ to $\theta \in \mathbb{R}^{20}$ so that the selected solution $y^*(\theta)$ achieves the lowest cost $c(y^*(\theta), x_c, \xi)$ possible. This cardinality-constrained selection problem can be solved very efficiently by taking the 3 coordinates of $\theta$ with the highest values.
\begin{equation}
    y^*(\theta) \in \argmax_{y \in \{0,1\}^{20}} \sum_{i=1}^{20} \theta_i y_i \quad \text{s.t.} \quad \sum_{i=1}^{20} y_i = 3,
\end{equation}

\subsection{Implementation details}

\paragraph{Generative model comparison.}

An in-depth comparison of the DDPM and Flow Matching implementations and their respective performances is beyond the scope of this work. We use a vanilla implementation of Flow Matching primarily to demonstrate the modularity of our framework, showing that it can accommodate any generative model capable of conditioning on the context $x$.

\paragraph{Model architecture.}
The common DDPM and Flow Matching network architecture is a MLP composed of two GELU-activated hidden layers, applied \emph{independently and with shared weights} to each of the $20$ products in the catalog. For product $i \in \{1,\dots,20\}$, the input $z_i$ is composed of the product-and-customer context $x_i$ (features of product $i$, aggregate catalog first and third quantile and mean, and the customer profile), the time-$t$ noised value $\theta_{t,i}$, and time $t$. The full prediction $\hat\theta = (\hat\theta_1,\dots,\hat\theta_{20}) \in \R^{20}$ is obtained by applying this MLP to every product independently and stacking the outputs.
\begin{align*}
x_i &= (x_{p_i}, x_p^{0.25}, \bar{x_p},x_p^{0.75}, x_c), && x_{p_i}\in \R^3, x_p^{0.25}\in \R^3, \bar{x_p}\in \R^3,x_p^{0.75}\in \R^3, x_c \in \R^5  \\
z_i &= (x_i,\, \theta_{t,i},\, t), && x_i \in \R^{17}, \quad \theta_{t,i} \in \R, \quad t \in \R \\
h_1 &= \mathrm{GELU}(W_1 z_i + b_1),
    && W_1 \in \R^{64 \times 19},
    \quad b_1 \in \R^{64} \\
h_2 &= \mathrm{GELU}(W_2 h_1 + b_2),
    && W_2 \in \R^{32 \times 64},
    \quad b_2 \in \R^{32} \\
\hat{\theta}_i &= W_3 h_2 + b_3,
    && W_3 \in \R^{1 \times 32},
    \quad b_3 \in \R^{1}.
\end{align*}

\paragraph{Hyperparameter}

We select hyperparameters of our methods in the following way: on each benchmark seed, we train models with parameters from the grids of Tables~\ref{tab:grid_sampler_ddpm}--\ref{tab:grid_sampler_flow}. We then select the hyperparameter combination that achieves the best mean gap on the validation set of the 20 seeds. The commonly selected sampler hyperparameters for both DDPM and Flow Matching strongly suggests that these parameters produce samples that induce solutions with low expected gaps. Similarly, we selected the hyperparameters for the Fenchel-Young loss ($\varepsilon$, number of samples) from the grid in Table~\ref{tab:grid_fyl} using the same procedure, and reused the selected values for Mirror Descent's inner Fenchel-Young loss. Mirror Descent's remaining hyperparameters were fixed a priori to the values reported in Table~\ref{tab:grid_mirror_descent}.

\begin{table}[h]
    \centering
    \caption{Hyperparameter grids used for the different optimization approaches. Bold values indicate the selected hyperparameters.}
    \label{tab:hyperparameter_grids}
    \begin{subtable}[t]{0.48\textwidth}
        \centering
        \caption{Sampler + DDPM}
        \label{tab:grid_sampler_ddpm}
        \begin{tabular}{llc}
            \toprule
            \textbf{Component} & \textbf{Parameter} & \textbf{Values} \\
             \midrule
            \multirow{7}{*}{Sampler}
                & $\beta$ & $\mathbf{200.0}$ \\
                & $N$ & $[\mathbf{30},\,50,\,100]$ \\
                & $m$ & $[30,\,50,\,\mathbf{100}]$ \\
                & $\mathrm{sched}$ & $[\mathbf{uni.},\,\mathrm{geom.}]$ \\
                & $T$ & $\mathbf{100.0}$ \\
             \midrule
            \multirow{10}{*}{DDPM}
                & $K$ & $[15,\,\mathbf{30}]$ \\
                & $B$ & $\mathbf{8}$ \\
                & $\eta$ & $\mathbf{10^{-3}}$ \\
                & $T_{\mathrm{steps}}$ & $[3,\,\mathbf{5},\,10]$ \\
                & $\mathrm{schedule}$ & $\mathbf{cosine}$ \\
                & $\mathrm{param.}$ & $\mathbf{x_0}$ \\
                & $\beta_{\mathrm{start}}$ & $\mathbf{10^{-4}}$ \\
                & $\beta_{\mathrm{end}}$ & $\mathbf{0.02}$ \\
            \bottomrule
        \end{tabular}
    \end{subtable}
    \hfill
    \begin{subtable}[t]{0.48\textwidth}
        \centering
        \caption{Sampler + Flow Matching}
        \label{tab:grid_sampler_flow}
        \begin{tabular}{llc}
            \toprule
            \textbf{Component} & \textbf{Parameter} & \textbf{Values} \\
             \midrule
            \multirow{7}{*}{Sampler}
                & $\beta$ & $\mathbf{200.0}$ \\
                & $N$ & $[\mathbf{30},\,50,\,100]$ \\
                & $m$ & $[30,\,50,\,\mathbf{100}]$ \\
                & $\mathrm{sched}$ & $[\mathbf{uni.},\,\mathrm{geom.}]$ \\
                & $T$ & $\mathbf{100.0}$ \\
             \midrule
            \multirow{8}{*}{FM}
                & $K$ & $[15,\,\mathbf{30}]$ \\
                & $B$ & $\mathbf{8}$ \\
                & $\eta$ & $\mathbf{10^{-3}}$ \\
                & $N_{\mathrm{steps}}$ & $[3,\,\mathbf{5},\,10]$ \\
                & $\mathrm{schedule}$ & $\mathbf{linear}$ \\
                & $\mathrm{param.}$ & $\mathbf{v}$ \\
            \bottomrule
        \end{tabular}
    \end{subtable}
    \vspace{1em}
    \begin{subtable}[t]{0.48\textwidth}
        \centering
        \caption{Fenchel-Young Loss}
        \label{tab:grid_fyl}
        \begin{tabular}{lc}
            \toprule
            \textbf{Parameter} & \textbf{Values} \\
             \midrule
            $K$ & $[15,\,\mathbf{30}]$ \\
            $\varepsilon$ & $[0.01,\,\mathbf{0.1},\,1.0]$ \\
            $n_{samples}$ & $[5,\,\mathbf{10}]$ \\
            $B$ & $\mathbf{8}$ \\
            \bottomrule
        \end{tabular}
    \end{subtable}
    \hfill
    \begin{subtable}[t]{0.48\textwidth}
        \centering
        \caption{Mirror Descent}
        \label{tab:grid_mirror_descent}
        \begin{tabular}{lc}
            \toprule
            \textbf{Parameter} & \textbf{Values} \\
             \midrule
            $K $ & $\mathbf{10}$ \\
            Iterations & $\mathbf{30}$ \\
            $\kappa$ & $\mathbf{5.0}$ \\
            $\varepsilon \quad \text{(from FYL)} $ & $\mathbf{0.1}$ \\
            $n_{samples} \quad \text{(from FYL)}$ & $\mathbf{10} $ \\
            \bottomrule
        \end{tabular}
    \end{subtable}
\end{table}

\subsection{Baselines}
We compare our generative approach against three baselines that recover a single decision $\hat y$ from training data, without the ability to sample a diverse set of solutions.

\textbf{$k$NN-5} is a nonparametric contextual baseline. Given a query context $x$, it retrieves the $k=5$ training instances $(x_i,\xi_i)$ whose contexts $x_i$ are closest to $x$ in Euclidean distance, and returns the solution minimizing the average realized cost over these neighbors:
\[
y\in \argmin_{y'\in\calY} \frac{1}{5}\sum_{i} c(y',x_i,\xi_i).
\]
We measure the training time of this method as the time required to construct the cost grid for every training instance and every feasible solution.
Importantly, in many applications the feasible set $\calY$ depends on the context $x$. For example, in shortest-path problems, the source and destination nodes determine the set of feasible paths. In such settings, a $k$NN approach based on directly comparing and reusing solutions from neighboring instances is no longer applicable, whereas decision-focused learning methods can generalize across context-dependent feasible sets.

\textbf{Fenchel-Young loss (FYL)} \citep{blondel_learning_2020} is an imitation-learning method: it trains a predictor $\hat\theta_w(x)$ end-to-end for the downstream top-3 selection decoder by minimizing a Fenchel-Young loss between $\hat\theta_w(x)$ and the anticipative optimal solution $y^*(x,\xi)$. The loss perturbs the predicted $\hat\theta_w(x)$ before decoding it, so that its gradient with respect to $\hat\theta_w(x)$ coincides with the gap between the resulting (perturbed) decoded solution and $y^*(x,\xi)$, avoiding the zero-almost-everywhere gradient of the decoder. At inference, $\hat\theta_w(x)$ is decoded through the top-$3$ oracle, with no perturbation, to produce a single assortment.

\textbf{Mirror Descent} \citep{bouvier_primal-dual_2026} is an imitation-learning scheme that trains a policy by unrolling a mirror-descent-style update on the simplex of assortment probabilities, using the observed anticipative optima as supervision; like FYL, it outputs a single decision by decoding the learned score vector at inference.

Finally, both FYL and Mirror Descent require access to optimal solutions during training, and, like $k$NN-5, collapse to a single deterministic decision at inference, in contrast with our approach's ability to sample a diverse set of near-optimal candidates. We summarize the main differences between the methods in Table~\ref{tab:baselines_comparison}.

\begin{table}[h]
\centering
\caption{Qualitative comparison of the baselines used in this paper.}
\label{tab:baselines_comparison}
\begin{tabular}{lcccc}
\toprule
Method & Handles $\calY(x)$ & Unsupervised & Oracle/Cost calls per train point & Predictions\\
 \midrule
$k$NN-5        & \textcolor{red}{\xmark} & \textcolor{green}{\cmark} & Card($\cal{Y})$  & Single\\
FYL            & \textcolor{green}{\cmark} & \textcolor{red}{\xmark} & $K\times n_{samples}$ & Single \\
Mirror Descent & \textcolor{green}{\cmark} & \textcolor{red}{\xmark} & $K\times n_{samples}\times \text{Iterations}$ & Single\\
 \midrule
Ours    & \textcolor{green}{\cmark} & \textcolor{green}{\cmark} & $K\times N\times m$ & Multiple\\
\bottomrule
\end{tabular}
\end{table}

\subsection{Numerical results}\label{sec:assortment_numerical_table}

We report the mean scores and computation times, along with their corresponding standard deviations, across the 20 benchmark seeds for each method in Table~\ref{tab:final_results}.

\begin{table}[!h]
    \centering 
    \caption{Predictive performance of the selected models and methods. We report the mean and standard deviation of the mean over test samples for each seed across the $20$ benchmark seeds. \textit{\% optimal} denotes the percentage of predictions $y$ achieving the optimal cost (i.e., $g(y)=0$). \textit{Gap $\leq 5\%$} denotes the percentage of predictions whose cost is within $5\%$ of the optimum (i.e.\ $g(y)\leq 0.05$). Bold results denote the two best-performing methods overall, whereas underlined results denote the best performance among our proposed methods.}
    \resizebox{\textwidth}{!}{%
    \begin{tabular}{lccccc}
        \toprule
        Method & \% optimal & Gap $\leq 5\%$ & Gap & Revenue & Train time (samples+fit) \\
        \toprule
        Random & $3.0\% \pm 1.1\%$ & $4.3\% \pm 2.1\%$ & $0.5845 \pm 0.0399$ & $3.445 \pm 0.450$ & --- \\
        Flow Matching & $21.6\% \pm 12.4\%$ & $27.6\% \pm 13.9\%$ & $0.3794 \pm 0.0806$ & $5.271 \pm 0.960$ & $57.49 \pm 2.23$\,s \\
        Flow Matching mode & $41.6\% \pm 18.4\%$ & $51.4\% \pm 21.2\%$ & $0.2390 \pm 0.1264$ & $6.555 \pm 1.471$ & " \\
        DDPM & $38.0\% \pm 17.6\%$ & $48.0\% \pm 21.7\%$ & $0.2421 \pm 0.1403$ & $6.548 \pm 1.555$ & $33.42 \pm 1.64$\,s \\
        DDPM mode & $\underline{43.8\% \pm 18.9\%}$ & $55.9\% \pm 25.3\%$ & $0.1951 \pm 0.1585$ & $6.977 \pm 1.650$ & " \\
        DDPM no Noise & $43.7\% \pm 20.3\%$ & $\underline{56.2\% \pm 26.6\%}$ & $\underline{0.1925 \pm 0.1690}$ & $\underline{7.005 \pm 1.689}$ & " \\
        \midrule
        FYL & $52.9\% \pm 29.7\%$ & $54.7\% \pm 29.8\%$ & $0.4208 \pm 0.3086$ & $5.083 \pm 2.871$ & $3.67 \pm 0.43$\,s \\
        MirrorDescent & $\mathbf{69.2\% \pm 15.6\%}$ & $\mathbf{80.5\% \pm 11.5\%}$ & $\mathbf{0.1190 \pm 0.0704}$ & $\mathbf{7.528 \pm 1.229}$ & $428.98 \pm 23.26$\,s \\
        kNN-5 & $\mathbf{61.2\% \pm 16.7\%}$ & $\mathbf{71.2\% \pm 15.5\%}$ & $\mathbf{0.1082 \pm 0.0491}$ & $\mathbf{7.580 \pm 1.107}$ & $0.35 \pm 0.06$\,s \\
        \bottomrule
    \end{tabular}%
    }
    \label{tab:final_results}\vspace{-1.5em}
\end{table}


\subsection{Supplementary results}



    

\paragraph{Best-of-$k$ results.} In Table~\ref{tab:results} we present the generative methods' scores in the case where the retailer has privileged information on $\xi$ and is able, on a small subset of options $(y_i)_{i \in \{1,\dots,3\}}$, to choose
the solution with minimal stochastic cost: $i^{*} \in \arg\min_{i \in \{1,\dots,3\}} c(y_i, x, \xi)$. We show that by predicting several solutions, DDPM benefits substantially from its
capacity to generate a variety of good solutions, and is then able to obtain a better mean \textit{Gap} and \textit{Revenue} than the $k$NN-5 and Mirror Descent baselines, though it remains behind on \textit{\% optimal} and, against Mirror Descent, on \textit{Gap $\leq 5\%$}; the equivalent random policy still performs
poorly. 
\begin{table}[h]
\centering
\caption{Predictive performance of the selected models and methods. We report the mean and standard deviation of the mean over test samples for each seed across the $20$ benchmark seeds. \textit{\% optimal} denotes the percentage of predictions $y$ achieving the optimal cost (i.e., $g(y)=0$). \textit{Gap $\leq 5\%$} denotes the percentage of predictions whose cost is within $5\%$ of the optimum (i.e.\ $g(y)\leq 0.05$). Bold results indicate the two best-performing methods overall.}
\resizebox{\textwidth}{!}{%
\begin{tabular}{lccccc}
\toprule
Method & \% optimal & Gap $\leq 5\%$ & Gap & Revenue & Train time (samples+fit) \\
\midrule
Random & $3.0\% \pm 1.1\%$ & $4.3\% \pm 2.1\%$ & $0.5845 \pm 0.0399$ & $3.445 \pm 0.450$ & --- \\
Random (best-of-2) & $5.7\% \pm 2.2\%$ & $8.2\% \pm 4.8\%$ & $0.4566 \pm 0.0588$ & $4.505 \pm 0.621$ & --- \\
Random (best-of-3) & $8.4\% \pm 3.1\%$ & $11.8\% \pm 6.2\%$ & $0.3826 \pm 0.0606$ & $5.116 \pm 0.698$ & --- \\
\midrule
Flow Matching & $21.6\% \pm 12.4\%$ & $27.6\% \pm 13.9\%$ & $0.3794 \pm 0.0806$ & $5.271 \pm 0.960$ & $57.49 \pm 2.23\,\mathrm{s}$ \\
Flow Matching (best-of-2) & $35.4\% \pm 15.3\%$ & $44.3\% \pm 17.8\%$ & $0.2136 \pm 0.0687$ & $6.642 \pm 1.039$ & " \\
Flow Matching (best-of-3) & $45.1\% \pm 15.9\%$ & $55.0\% \pm 17.9\%$ & $0.1433 \pm 0.0548$ & $7.223 \pm 1.056$ & " \\
Flow Matching mode & $41.6\% \pm 18.4\%$ & $51.4\% \pm 21.2\%$ & $0.2390 \pm 0.1264$ & $6.555 \pm 1.471$ & " \\
\midrule
DDPM & $38.0\% \pm 17.6\%$ & $48.0\% \pm 21.7\%$ & $0.2421 \pm 0.1403$ & $6.548 \pm 1.555$ & $33.42 \pm 1.64\,\mathrm{s}$ \\
DDPM (best-of-2) & $52.3\% \pm 16.5\%$ & $63.0\% \pm 19.2\%$ & $0.1438 \pm 0.0978$ & $7.335 \pm 1.327$ & " \\
DDPM (best-of-3) & $\mathbf{60.9\% \pm 14.4\%}$ & $\mathbf{71.5\% \pm 15.9\%}$ & $\mathbf{0.1052 \pm 0.0732}$ & $\mathbf{7.627 \pm 1.198}$ & " \\
DDPM mode & $43.8\% \pm 18.9\%$ & $55.9\% \pm 25.3\%$ & $0.1951 \pm 0.1585$ & $6.977 \pm 1.650$ & " \\
DDPM no Noise & $43.7\% \pm 20.3\%$ & $56.2\% \pm 26.6\%$ & $0.1925 \pm 0.1690$ & $7.005 \pm 1.689$ & " \\
\midrule
FYL & $52.9\% \pm 29.7\%$ & $54.7\% \pm 29.8\%$ & $0.4208 \pm 0.3086$ & $5.083 \pm 2.871$ & $3.67 \pm 0.43\,\mathrm{s}$ \\
MirrorDescent & $\mathbf{69.2\% \pm 15.6\%}$ & $\mathbf{80.5\% \pm 11.5\%}$ & $0.1190 \pm 0.0704$ & $7.528 \pm 1.229$ & $428.98 \pm 23.26\,\mathrm{s}$ \\
kNN-5 & $61.2\% \pm 16.7\%$ & $71.2\% \pm 15.5\%$ & $\mathbf{0.1082 \pm 0.0491}$ & $\mathbf{7.580 \pm 1.107}$ & $0.35 \pm 0.06\,\mathrm{s}$ \\
\bottomrule
\end{tabular}
}
\label{tab:results}
\end{table}

\paragraph{Benchmark variability}

\begin{figure}[ht]
    \centering
    
    \begin{subfigure}{\linewidth}
        \centering
        \includegraphics[width=\linewidth]{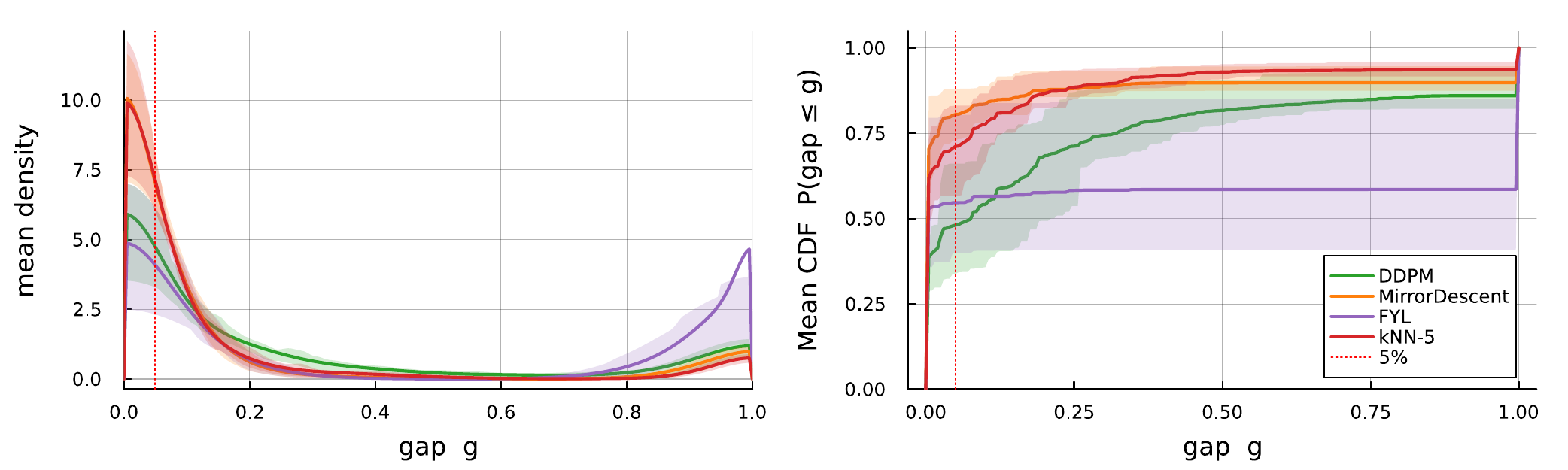}
        \caption{Selected methods' mean performance across the 20 seeds. The shaded band shows the first and third quartiles.}
        \label{fig:gap_seed_std}
    \end{subfigure}

    \vspace{0.5em}

    \begin{subfigure}{\linewidth}
        \centering
        \includegraphics[width=\linewidth]{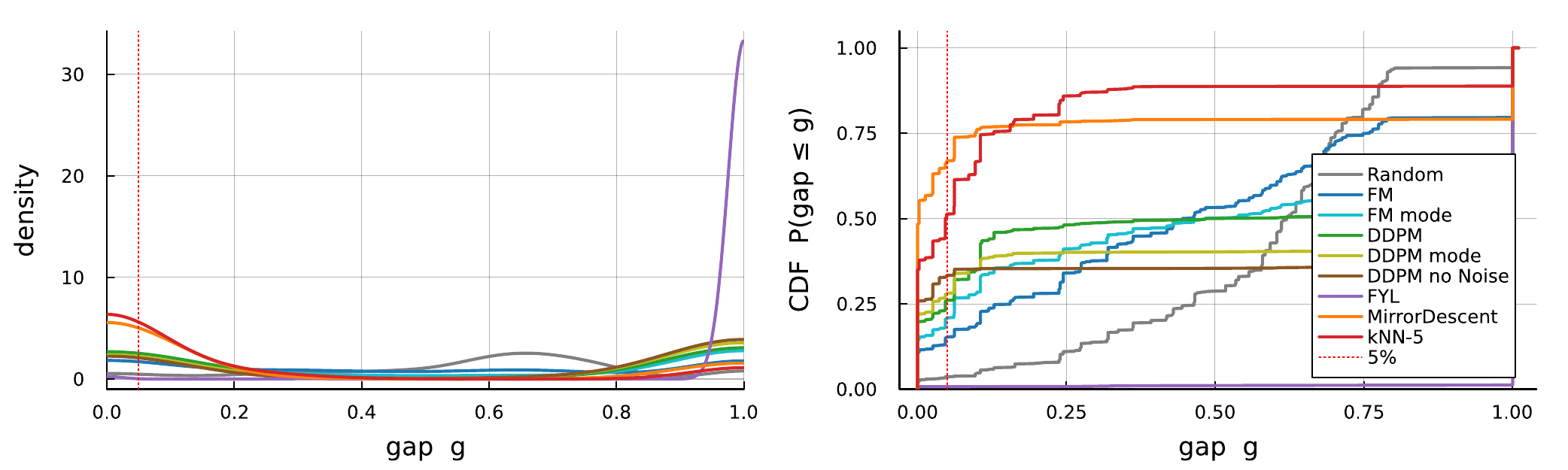}
        \caption{Seed 1}
        \label{fig:gap_seed_1}
    \end{subfigure}

    \vspace{0.5em}

    \begin{subfigure}{\linewidth}
        \centering
        \includegraphics[width=\linewidth]{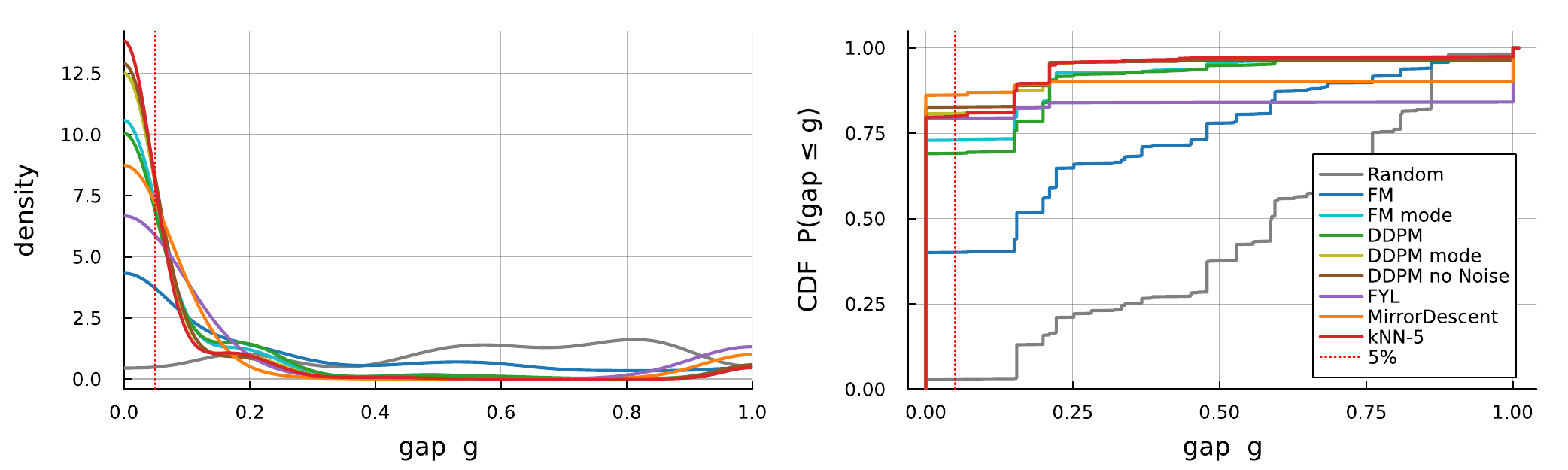}
        \caption{Seed 2}
        \label{fig:gap_seed_2}
    \end{subfigure}

    \caption{Distribution and cumulative distribution functions of the optimality gap.}
    \label{fig:gap_distributions_cdfs}
\end{figure}

We observe substantial variability in performance across benchmark seeds, particularly for the Fenchel-Young loss imitation learning method, as evidenced by the standard deviations reported in Table~\ref{tab:results} and  the quartiles reported in Figure~\ref{fig:gap_seed_std} for selected methods. To further characterize this variability, Figures~\ref{fig:gap_seed_1} and~\ref{fig:gap_seed_2} show the corresponding gap distributions for the first and second benchmark seeds, respectively.

\section{A way to achieve better optimality gaps with generative models}
\label{sec:rho2}

By slightly changing the target distribution and making an additional assumption it is possible to improve the expected gap of solutions provided by our generative method.

Instead of targeting the conditional mixture over optimal regions :
\[\rho^1_\beta(\theta|x)= \bbE_{\xi | x}\big[
   \rho_\beta(\theta | x, \xi) \big]\]
One can target the distribution $\rho^2_\beta(\cdot|x)$ that concentrates on vertices with minimal expected cost:
\[\rho^2_\beta(\theta|x) \propto \exp(-\beta\bbE_{\xi|x} \big[c(y^*(\theta),x,\xi)\big] -||\theta||^2/2)\]

However this can be only done if it is possible to estimate the expectation $\bbE_{\xi|x} \big[c(y^*(\theta),x,\xi)\big]$ by for instance being able to sample different noises $\xi$ for a single context $x$, i.e.\ sampling $(x,\xi_i)_{i\in\{1\dots n\}}$.

We leave the exploration of this alternative target to future work.



\end{document}